\ifx\XeTeXversion\undefined
\pdfoutput=1
\fi
\documentclass[10pt,twocolumn,letterpaper]{article}

\usepackage[pagenumbers]{cvpr}

\usepackage{cuted}
\usepackage{currfile}
\usepackage{caption}
\usepackage{multirow}
\usepackage{colortbl}

\newcommand{\bestscore}[1]{{\fontfamily{lmr}\fontseries{bx}\selectfont #1}}
\newcommand{\secondscore}[1]{\underline{#1}}

\definecolor{cvprblue}{rgb}{0.21,0.49,0.74}
\usepackage[pagebackref,breaklinks,colorlinks,allcolors=cvprblue]{hyperref}

\title{SparCity: Grounding 3D Generative Priors with Sparse Satellite Observations for Training-Free City-Scale Gaussian Splatting}

\author{Yixiao Wang \qquad Xuejun Huang \qquad Yi Wan \qquad Yongjun Zhang\\
School of Remote Sensing and Information Engineering, Wuhan University, Wuhan, China\\
{\tt\small wangyx379@whu.edu.cn}
}

\begin{document}
\maketitle
\begin{strip}
\vspace{-1.2em}
\centering
\makebox[\linewidth][c]{\includegraphics[width=1.02\linewidth,height=2.28in]{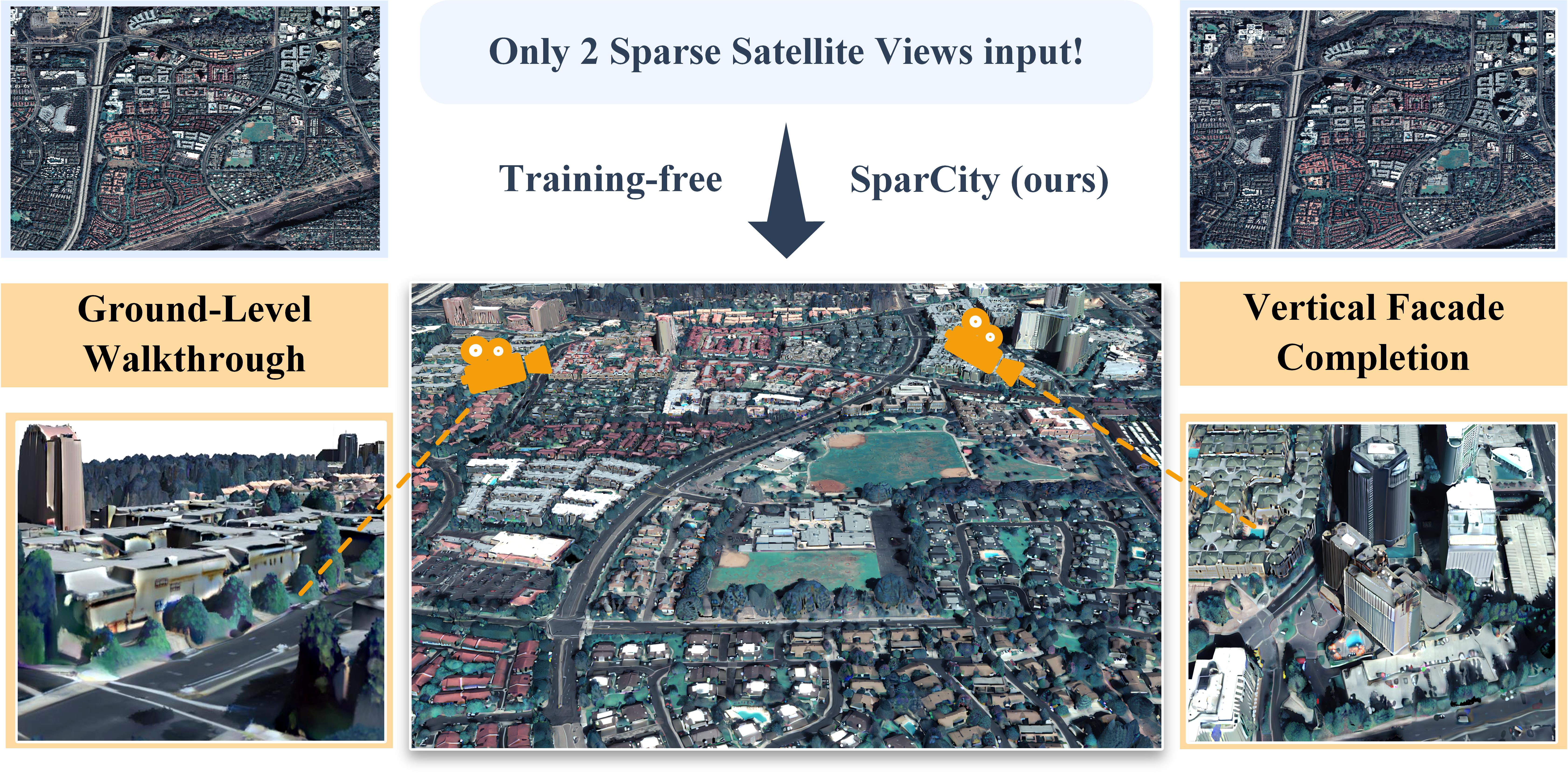}}
\captionsetup{hypcap=false}
\captionof{figure}{Taking only two sparse satellite images from the
IARPA MVS3D benchmark, SparCity reconstructs an approximately $5~\text{km}^2$ navigable
3D Gaussian Splatting scene; the insets illustrate the city-scale context, vertical
facades, and ground-level walkthrough details.
}
\captionsetup{hypcap=true}
\label{fig:city_scale_result}
\vspace{-0.6em}
\end{strip}

\begin{abstract}
Reconstructing navigable 3D urban scenes from satellite imagery is pivotal for digital twins yet hindered by the extreme perspective extrapolation of near-nadir orbital views, which capture horizontal layouts but leave vertical facades heavily foreshortened or occluded. While per-scene optimization collapses without dense multi-view sequences for initialization, feed-forward 3D generative models lack metric physical grounding, causing elevation drift and distorted building footprints. To resolve this tension, we propose \textbf{SparCity}, a training-free framework that steers a frozen 3D generative prior with sparse satellite observations to reconstruct metric-accurate, city-scale 3D Gaussian Splatting (3DGS) scenes. SparCity first lifts stereo digital surface models (DSMs) into an observation-anchored surfel scaffold, establishing a stratified prior that anchors observed surface geometry while delineating free space and unobserved regions. To complete unobserved regions, we design a unified satellite-anchored local routing cross-attention mechanism that projects 3D spatial queries to image coordinates across structural geometry and appearance latent generation, strictly anchoring observed rooftops to physical satellite pixels while routing auxiliary oblique views to guide generative facade completion. Finally, an observation-guided residual color calibration step aligns decoded Gaussians with source satellite views, eliminating generative color drift and restoring authentic radiometric appearance. Extensive evaluations on US3D and IARPA benchmarks confirm that SparCity outperforms existing satellite reconstruction and 3D generation baselines in geometric accuracy and walkthrough realism. Notably, with as few as two satellite images, SparCity scales seamlessly to expansive, 5~km$^2$ navigable urban blocks on a single consumer-grade GPU without task-specific training.\\[4pt]
Project page: \url{https://closesensor.github.io/SparCity/}
\end{abstract}

\clearpage
\section{Introduction}
\label{sec:intro}

City-scale 3D scenes with ground-level walkthroughs are pivotal for urban
planning, simulation, navigation, and geographic visualization~\cite{stouffs2022virtual,qian2026abot}. Satellite
imagery offers a natural source for this scale given its wide-area coverage
and calibrated imaging models~\cite{rupnik20183d,zhao2023review,Lee2025SkyfallGS,zhang2026survey,qian2026abot}.
However, near-nadir orbital views capture horizontal layouts but leave
vertical building facades heavily foreshortened or occluded. More critically,
in practical satellite photogrammetry, acquiring dense multi-view sequences
is rarely feasible; an urban region is typically represented by only two or
three registered views, constrained by rigid stereo coordination or complex
multi-date illumination variations~\cite{facciolo2017automatic,krauss2019cross,Zhang2023SparseSatNeRF,zhang2025brdf}.
Consequently, reconstructing complete, geographically faithful 3D scenes
supporting walkthroughs from such extremely sparse observations remains a
formidable challenge.

Existing satellite-based Neural Radiance Fields (NeRF) and 3D Gaussian
Splatting (3DGS) methods~\cite{mildenhall2021nerf,kerbl20233d} fit scene representations to available views using
geometric or photometric regularization~\cite{mari2022sat,Mari2023EONeRF,Zhang2024SatensoRF,aira2025gaussian,Sun2025SparseSatelliteNeRF}.
While advanced paradigms incorporate generative refinement to synthesize
unobserved details, they still fundamentally rely on multi-view satellite
images for scene initialization and iterative updates~\cite{Lee2025SkyfallGS,Kim2026SatSplatDiff}.
Under sparse inputs, however, the initialization becomes incomplete,
depriving subsequent optimization of reliable geometric and photometric
signals and leading to unstable surfaces, severe structural holes, or
view-inconsistent artifacts. In parallel, as image-conditioned 3D asset
generation has rapidly advanced~\cite{Xiang2025TrellisTwo},
recent studies increasingly extend object-level priors to large-scene
synthesis~\cite{Yoon2026Extend3D,Liu2026EarthCrafter}. Although these models
infer plausible structures beyond directly observed pixels, relying solely on
superficial image appearance without explicit geographic conditioning fails
to guarantee absolute geometric fidelity. Consequently, synthesized buildings
and terrain often drift from physical satellite measurements, yielding
suboptimal geometric accuracy in sparsely observed areas.

Therefore, the central challenge is to tightly couple sparse physical
evidence with generative 3D priors, anchoring observed surfaces to provide
spatial guidance while leveraging structural priors to plausibly complete
unobserved regions. To this end, we introduce \textbf{SparCity}, a
training-free framework that steers a frozen 3D foundation model with sparse
physical satellite observations for city-scale 3D Gaussian Splatting (3DGS).
SparCity first converts an image-derived stereo Digital Surface Model (DSM)
into an observation-anchored geometric scaffold to provide geometric
initialization and boundary constraints, from which four-directional oblique
views are rendered to supply unseen facade context. Building upon this
scaffold, we embed a unified \textit{satellite-anchored local routing
cross-attention} mechanism directly into the cross-attention layers of the
frozen \textsc{TRELLIS} model. Operating throughout Sparse Structure (SS)
geometry and Structured Latent (SLat) appearance generation, it dynamically
projects 3D spatial queries to physical image coordinates, strictly anchoring
observed rooftops to real satellite pixels while routing auxiliary oblique
views to guide generative facade completion. Finally, a satellite-guided
residual color calibration step aligns decoded Gaussians with source satellite
observations, eliminating generative color drift and restoring authentic
radiometric appearance.

We evaluate SparCity on the US3D and IARPA urban benchmarks using sparse
satellite inputs, with as few as two views per region. Extensive experiments
demonstrate that SparCity outperforms existing satellite reconstruction and
3D generation baselines in metric elevation accuracy, nadir fidelity, and
novel-view walkthrough realism. Furthermore, anchored in calibrated world
coordinates, our framework directly merges spatial Gaussian tiles to
construct expansive city-scale scenes on a single consumer-grade GPU without
task-specific retraining.

Our main contributions are summarized as follows:
\begin{itemize}
  \item We introduce a task-training-free framework for city-scale 3D Gaussian
  generation, steering a frozen 3D foundation model with sparse physical
  satellite observations from as few as two views.
  \item We propose lifting DSMs into an observation-anchored surfel scaffold,
  establishing a stratified spatial prior that provides geometric
  initialization and physical boundary constraints for subsequent 3D
  generation.
  \item We design a satellite-anchored local routing cross-attention
  mechanism directly embedded into the frozen generative prior, coordinating
  3D spatial queries with physical image coordinates to guide both geometry
  and appearance generation.
\end{itemize}
\section{Related Work}
\label{sec:related}

\subsection{Per-scene satellite optimization}
Neural scene representations first brought differentiable novel-view
synthesis to satellite photogrammetry. Sat-NeRF and EO-NeRF adapt NeRF~\cite{mildenhall2021nerf} to
satellite imaging with RPC cameras, shadow reasoning, and transient
modeling~\cite{mari2022sat,Mari2023EONeRF}, while SAT-NGP and
SatensoRF improve per-scene fitting efficiency for large satellite
footprints~\cite{billouard2024sat,Zhang2024SatensoRF}. Subsequent studies
incorporate depth or multi-view geometric and semantic constraints to mitigate
observation sparsity~\cite{Zhang2023SparseSatNeRF,Sun2025SparseSatelliteNeRF}.
Explicit Gaussian representations have since advanced satellite rendering and
surface recovery: EOGS adapts 3DGS~\cite{kerbl20233d} to satellite image formation; SatSplat and
GU-GS integrate explicit surface geometry and normal regularization; and SA-GS
models seasonal appearance variations~\cite{kerbl20233d,aira2025gaussian,song2026satsplat,Ding2026GUGS,Xu2026SAGS}.
To tackle unobserved vertical structures, recent pioneers like Skyfall-GS and
SatSplatDiff incorporate 2D image diffusion priors to refine rendered views,
iteratively updating the 3D scene to enhance facade appearance
rendering~\cite{Lee2025SkyfallGS,Kim2026SatSplatDiff}. Nonetheless, these
optimization-based frameworks fundamentally rely on sufficiently rich
multi-view sequences for reliable geometric initialization. In practical
scenarios with sparse satellite views, severe nadir bias fails to establish
dependable initial geometry, depriving the subsequent generative refinement of
reliable geometric and photometric guidance and inevitably resulting in
structural voids, distorted facades, or optimization divergence.

\subsection{Sparse-view Gaussian reconstruction}
Generalizable satellite reconstruction amortizes scene prediction across
training regions, avoiding prolonged optimization at each target site. rpcPRF
first constructs an RPC-aware multiplane radiance field from single or sparse
satellite views~\cite{Zhang2024RpcPRF}. For Gaussian representations, SkySplat
embeds RPC geometry into feed-forward multi-temporal satellite-to-GS
reconstruction, and SatSurfGS predicts 2D Gaussian surfaces via
confidence-aware multi-view fusion~\cite{Huang2026SkySplat,Chen2026SatSurfGS}.
SkySplat-OV extends this line to open-vocabulary scene understanding by learning
language-aware Gaussians from sparse satellite views~\cite{huang2026skysplatov}.
Because these generalizable models are trained exclusively on overhead
satellite acquisitions, the resulting 3D Gaussians achieve commendable
rendering fidelity and depth accuracy from nadiral viewpoints. However,
lacking explicit supervision from oblique angles and vertical structures, they
exhibit poor multi-view geometric consistency and severe structural
degradation when synthesizing views deviating from nadir. In contrast,
\textbf{SparCity} grounds a frozen 3D generative prior with real physical
satellite observations to plausibly complete these unobserved facade regions,
routing physical evidence to geographically corresponding latent queries to
safeguard cross-view geometric coherence.

\subsection{Generative-driven city reconstruction}
General-purpose 3D foundation models, such as TRELLIS and TRELLIS.2, provide
powerful generative priors through structured latent spaces for scalable 3D
generation~\cite{Xiang2025Trellis,Xiang2025TrellisTwo}. Building upon these
priors, EvoScene and Extend3D compose or spatially extend locally generated
content to synthesize larger scenes without task-specific
retraining~\cite{Zheng2026EvoScene,Yoon2026Extend3D}, while EarthCrafter
explores geographic-scale generation with dual-sparse latent
diffusion~\cite{Liu2026EarthCrafter}. To specialize generative models for urban
reconstruction, several frameworks train task-specific networks to predict city
geometry or appearance from satellite conditions~\cite{Li2024Sat2Scene,wang2025sat2realcity,Hua2025Sat2City,hua2026sat2city,Yao2025CitySculpt,lu2026yo,qian2026sat3dgen,hu20263d,wu2026feed, wardle2026kodama}.
For instance, From Orbit to Ground~\cite{Yu2026Orbit2Ground} combines a 2.5D
geometric representation with a separate 2D image texture restoration network.
However, such task-specific paradigms require substantial domain training
data and computational resources, whereas unconstrained 3D generative priors
fail to guarantee true geographic metric fidelity when deployed on real
satellite measurements. In contrast to heavy task-specific training or naive
image conditioning, \textbf{SparCity} establishes an observation-guided,
training-free paradigm. By constructing an observation-anchored surfel scaffold
and embedding local routing cross-attention directly into a frozen 3D
foundation model, SparCity actively constrains generative completion with
physical measurements, achieving metric-accurate geometry and view-consistent
3DGS walkthroughs.
\section{Method}
\label{sec:method}

\begin{figure*}[t]
  \centering
  \includegraphics[width=\linewidth]{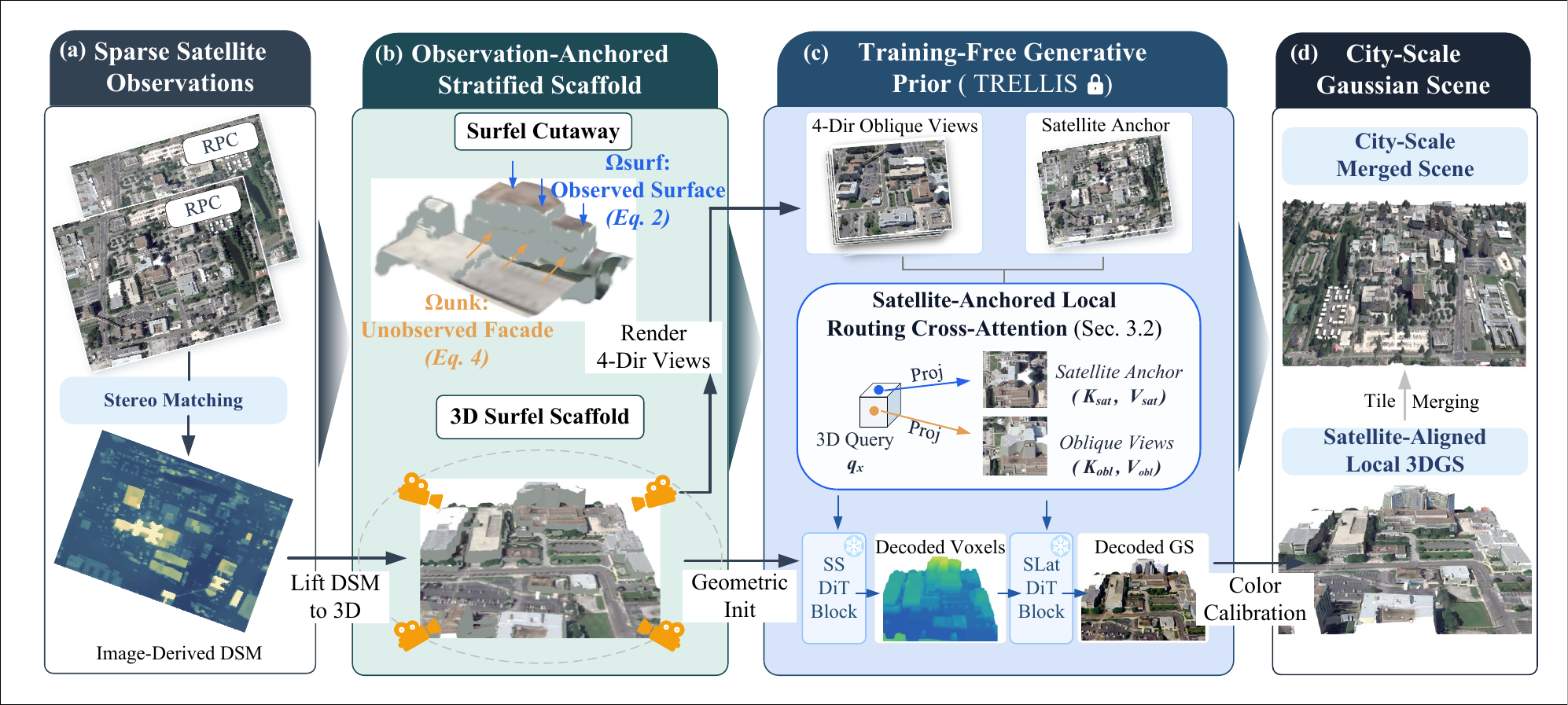}
  \caption{\textbf{Overview of SparCity.} Sparse satellite images and a stereo DSM form an observation-anchored surfel scaffold. Local routing cross-attention guides a frozen \textsc{TRELLIS} prior to complete unobserved facades, while residual color calibration aligns the decoded Gaussians with the source images for city-scale rendering.}
  \label{fig:overview}
\end{figure*}

We consider a geographic region observed by $N=2$ sparse satellite RGB images $\mathcal{I}_j$ with rational polynomial coefficient (RPC) camera
models $\mathcal{R}_j$ ($j=1,2$). An algorithmic Digital Surface Model (DSM) $H$ is computed from these stereo observations. Our goal is to reconstruct
a world-referenced 3D Gaussian Splatting (3DGS) scene that supports both metric elevation mapping and realistic novel-view synthesis. 
As summarized in Fig.~\ref{fig:overview}, \textbf{SparCity} realizes this through an observation-guided,
training-free pipeline: we first construct an observation-anchored surfel scaffold with spatial zoning (Sec.~\ref{sec:method_scaffold}); then steer a frozen 3D
foundation model via satellite-anchored local routing cross-attention across geometry and appearance generation (Sec.~\ref{sec:routing}); and
finally apply a satellite-guided residual color calibration for seamless scene export (Sec.~\ref{sec:appearance}).

\subsection{Observation-anchored geometric scaffold}
\label{sec:method_scaffold}
While scene-level 3D generative models like EvoScene~\cite{Zheng2026EvoScene}, Extend3D~\cite{Yoon2026Extend3D}, and recent multi-view
extension paradigms~\cite{Lee2026LargeScaleMesh} demonstrate
impressive synthesis capabilities, directly applying their unconstrained spatial priors to sparse satellite observations causes
severe geometric degradation, as nadir views lack vertical facade evidence. To regularize this ill-posed problem, our key insight
is to ground the generative prior with an explicit physical scaffold. We first obtain a stereo-matched DSM $H$ on a regular 2D grid using the
open-source S2P pipeline~\cite{DeFranchis2014Stereo} equipped with
FoundationStereo~\cite{Wen2025FoundationStereo}, along with a binary mask
$M$ marking valid cells. Alternatively, $H$ can be obtained from other dense
matching algorithms or LiDAR point clouds. More details are provided in
Supplementary Material A.1. We then lift this 2.5D DSM into a 3D surfel (surface element)
scaffold, establishing a stratified spatial prior over observed surfaces
($\Omega_{\text{surf}}$), the free-space domain ($\Omega_{\text{free}}$),
and unobserved regions ($\Omega_{\text{unk}}$).

At each cell $k$ on the DSM grid, the ground coordinates $(x_k, y_k)$ and
height $H_k$ define a 3D surfel centered at $\mathbf{p}_k = (x_k, y_k, H_k)$.
In locally smooth regions, its normal $\mathbf{n}_k$ is computed from the
height gradients, forming the observed surface domain $\Omega_{\text{surf}}$:
\begin{equation}
  \mathbf{n}_k = \frac{(-\partial_xH_k, -\partial_yH_k, 1)}{\|(-\partial_xH_k, -\partial_yH_k, 1)\|_2},
  \label{eq:roof_normal}
\end{equation}
\begin{equation}
  \Omega_{\text{surf}} = \{(\mathbf{p}_k, \mathbf{n}_k) \mid M_k = 1\},
  \label{eq:roof}
\end{equation}
where $\partial_x H_k$ and $\partial_y H_k$ denote local horizontal gradients
and $M_k = 1$ indicates a reliable stereo match. Because $\mathbf{n}_k$
always has a positive vertical component, $\Omega_{\text{surf}}$ captures
top-down observed overhead surfaces.

\begin{figure*}[!t]
  \centering
  \includegraphics[width=\textwidth]{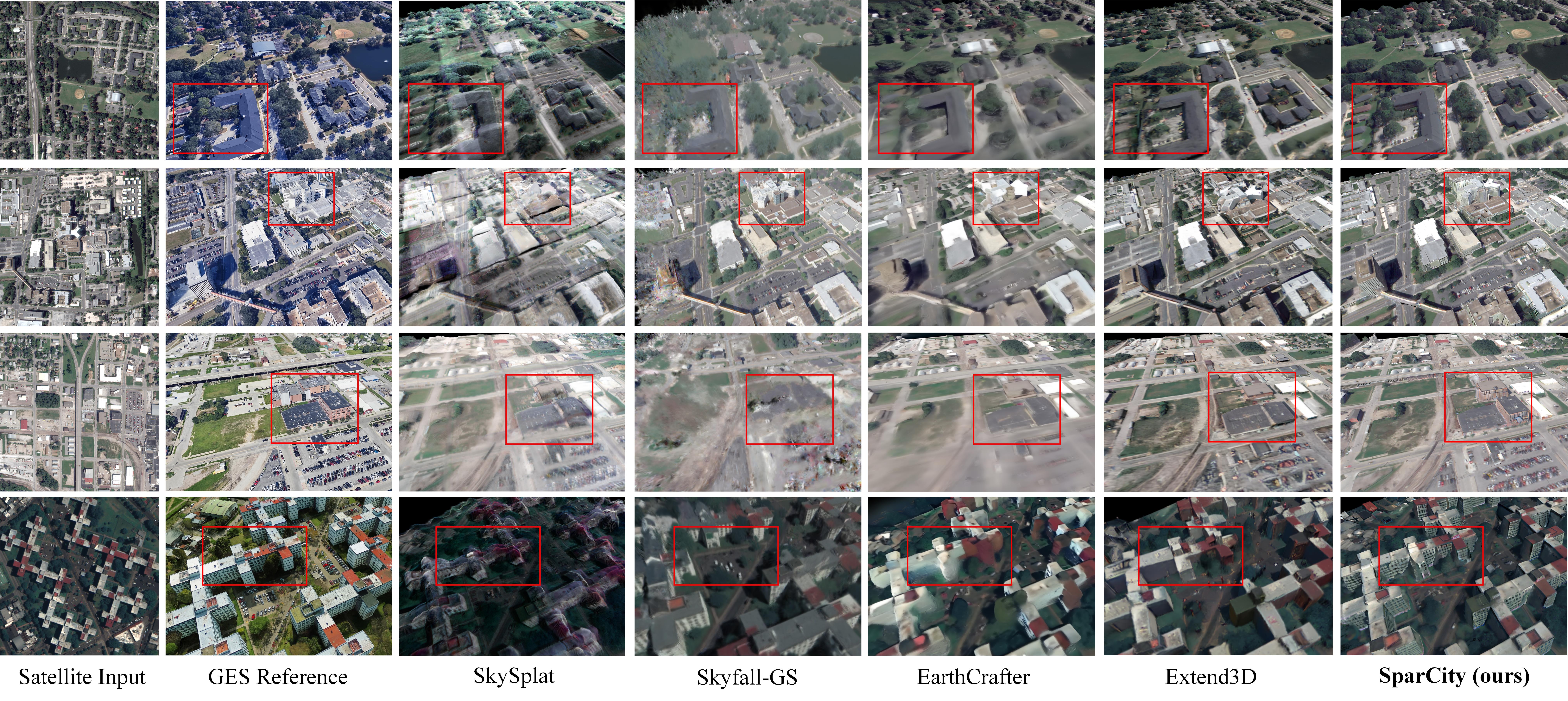}
  \caption{Qualitative comparison on JAX~020, JAX~068, OMA~315, and IARPA~002.}
  \label{fig:qualitative_comparison}
\end{figure*}

To avoid smoothing artifacts across sharp height discontinuities (e.g.,
building drop-offs), gradients are restricted to continuous patches, and
vertical surfels are injected to seal elevation drops between adjacent
surfaces. Since vertical walls suffer severe foreshortening or occlusion
from near-nadir orbits, they constitute the unobserved facade domain
$\Omega_{\text{unk}}$:
\begin{equation}
  \mathbf{n}_e = \frac{(x_l - x_k, y_l - y_k, 0)}{\|(x_l - x_k, y_l - y_k, 0)\|_2},
  \label{eq:edge_normal}
\end{equation}
\begin{equation}
  \Omega_{\text{unk}} = \{ (\mathbf{p}_e, \mathbf{n}_e) \mid (k,l) \in \mathcal{E}, z \in [H_l, H_k] \},
  \label{eq:edge}
\end{equation}
where $\mathcal{E}$ indexes adjacent cell pairs across height discontinuities
from higher cell $k$ to lower cell $l$, $\mathbf{p}_e = (\bar{x}_e, \bar{y}_e,
z)$ denotes vertical boundary points at the cell-pair midpoint sampled at
the grid resolution, and $\mathbf{n}_e$ is the outward horizontal unit normal.
Together, $\mathcal{S}(H) = \Omega_{\text{surf}} \cup \Omega_{\text{unk}}$
forms the complete scaffold, while the empty volume above valid DSM surfaces
defines the free-space domain $\Omega_{\text{free}}$ along unobstructed
sightlines.
In the subsequent generative stages, $\mathcal{S}(H)$ provides geometric
initialization for Sparse Structure generation, while $\Omega_{\text{surf}}$
anchors absolute overhead elevations. Within this envelope,
$\Omega_{\text{unk}}$ bounds the vertical regions where the frozen 3D prior
completes missing facades, and $\Omega_{\text{free}}$ suppresses floating
hallucinations.
Finally, following the render-and-edit step used in Skyfall-GS~\cite{Lee2025SkyfallGS}, we render four-directional orbiting oblique views at a $45^\circ$ depression
angle from this geometric scaffold and refine them with FLUX.1-dev-based FlowEdit~\cite{Kulikov2025FlowEdit, BlackForestLabs2024FluxDev} to add plausible, natural-looking texture details.
The refined views provide auxiliary facade cues for the subsequent routing mechanism.
More details are provided in Supplementary Material A.1 and A.2.

\subsection{Satellite-anchored local routing cross-attention}
\label{sec:routing}
Sparse satellite images provide reliable physical evidence only where their near-nadir rays intersect the scene, whereas auxiliary oblique views
describe the vertical surfaces those rays miss. Naively concatenating these conditions or globally averaging attention outputs fails to capture
this underlying geographic correspondence, as a latent token might attend to distant, unrelated pixels. We resolve this by making spatial
correspondence mathematically explicit inside every routed cross-attention layer. Inspired by logit-level attention biases in language
modeling~\cite{Raffel2020T5} and spatially modulated visual cross-attention~\cite{Gao2021SMCA}, we add an observation-derived bias to every
image cross-attention layer of the frozen \textsc{TRELLIS} SS and SLat flows while retaining their pretrained projections.

Let $\mathbf{q}_x$ be the feature of the frozen \textsc{TRELLIS} latent token at world position $x$ within the SS or SLat stream. The token's
voxel-grid location is mapped to $x$ using the generation block's geographic origin and voxel spacing. The image encoder extracts features
from both satellite observations and auxiliary oblique views, from which the original cross-attention projections form keys $\mathbf{K}$ and
values $\mathbf{V}$. To establish physical grounding, we project the 3D position $x$ to the 2D coordinate $\tilde{\pi}_v(x)$ on each view
$v$ using its respective camera model.

Instead of global attention, only a local, geometrically admissible neighborhood contributes to the query. For a patch coordinate $u$ in
view $v$, we define a spatial attention bias $b_{v,u}(x)$ by
\begin{equation}
    b_{v,u}(x) = -\frac{\|u-\tilde\pi_v(x)\|_2^2}{2\sigma_v^2(x)} + \log m_{v,u}(x),
    \label{eq:spatial_bias}
\end{equation}
where $\sigma_v(x)$ represents the projected footprint of the query, and $m_{v,u}(x)$ masks patches outside the valid support. The footprint
follows the voxel size and the projection scale of each view. The final cross-attention output $\hat{\mathbf{q}}_x$ is given by
\begin{equation}
    \hat{\mathbf{q}}_x = \text{Softmax}\left(\frac{\mathbf{q}_x \mathbf{K}^\top}{\sqrt{d}} + b(x)\right)\mathbf{V}.
    \label{eq:routed_attn}
\end{equation}
This mechanism dynamically routes 3D queries to geographically corresponding image evidence. More details are provided in Supplementary Material A.3. Real satellite pixels strictly anchor observed
rooftops, while auxiliary oblique views guide the synthesis of missing facades. The routed attention responses shape the SS and SLat latents,
which the frozen voxel and 3DGS decoders turn into coherent geometry and natural, detailed appearance, respectively. Through this explicit routing, SparCity steers 3D generation
to produce metric-accurate geometries and view-consistent appearances, effectively bridging physical measurement with the generative prior.

\subsection{Observation-guided residual color calibration}
\label{sec:appearance}

While the structured-latent decoding yields 3D Gaussians with coherent geometry, the reconstructed colors often exhibit generative drifts deviating from
source radiometric properties. To reconcile generated appearance with physical observations without overwriting generative local details, we introduce an
observation-guided residual color calibration step.

For each tile $t$, we model the radiometric correction as a spatially varying field $T_t=(g_t, b_t)$, comprising gain $g_t$ and bias $b_t$ factors defined over
the horizontal scene coordinates. For a Gaussian $i$ with decoded base color $\mathbf{c}_i$ at world position $\mathbf{x}_i$, the calibrated
color $\tilde{\mathbf{c}}_i$ is computed as:
\begin{equation}
    \tilde{\mathbf{c}}_i = g_t(x_i^{xy}, \ell_i) \odot \mathbf{c}_i + b_t(x_i^{xy}, \ell_i),
    \label{eq:color_transform}
\end{equation}
where $x_i^{xy}$ denotes the horizontal position, $\ell_i$ is the decoded luminance of $\mathbf{c}_i$, and $\odot$ denotes channel-wise multiplication. To
solve for $T_t$, we minimize the photometric residual error against the physical satellite observations $\mathcal{I}_j$ within the valid tile
support $\mathcal{P}_{j,t}$:
\begin{equation}
    \mathcal{L}_{\text{sat}}(T_t) = \sum_{j=1}^{N} \mathbb{E}_{p \in \mathcal{P}_{j,t}} \big\| \hat{I}_j(p; T_t) - I_j(p) \big\|_1,
    \label{eq:color_objective}
\end{equation}
where $\hat{I}_j$ is the rendered image with calibrated colors $\{\tilde{\mathbf{c}}_i\}$. Since $T_t$ is optimized over satellite observations, it implicitly captures
the spatial radiometric tendencies of the input data. This lightweight residual optimization preserves the high-frequency generative details while globally
aligning the scene's color distribution with the physical source, ensuring seamless cross-tile appearance consistency essential for expansive urban walkthroughs.

\section{Experiments}
\label{sec:experiments}

\subsection{Experimental setup}
\label{sec:exp_setup}

\begingroup
\setlength{\parskip}{0pt}
\noindent{\fontencoding{OT1}\fontfamily{cmr}\fontseries{bx}\selectfont Datasets.} We evaluate our framework across 11 diverse urban
regions spanning two satellite benchmarks. We test five Jacksonville scenes
(JAX~020, 022, 068, 070, and 113) and three Omaha scenes (OMA~212, 278, and 315)
from the US3D benchmark~\cite{Bosch2019US3D}, covering varied residential and
commercial layouts. For broader geographical evaluation, we include three urban
scenes (001--003) from the Intelligence Advanced Research Projects Activity
(IARPA) dataset within the MVS3D benchmark~\cite{Bosch2016MVS3D}, following the
evaluation protocols of EOGS~\cite{aira2025gaussian} and SkySplat~\cite{Huang2026SkySplat}.
The IARPA scenes present complex, non-gridded structures that challenge
geometric generalization. Both benchmarks provide airborne LiDAR DSM ground
truth for metric-height evaluation.

\begin{figure}[!t]
  \centering
  \includegraphics[width=\columnwidth]{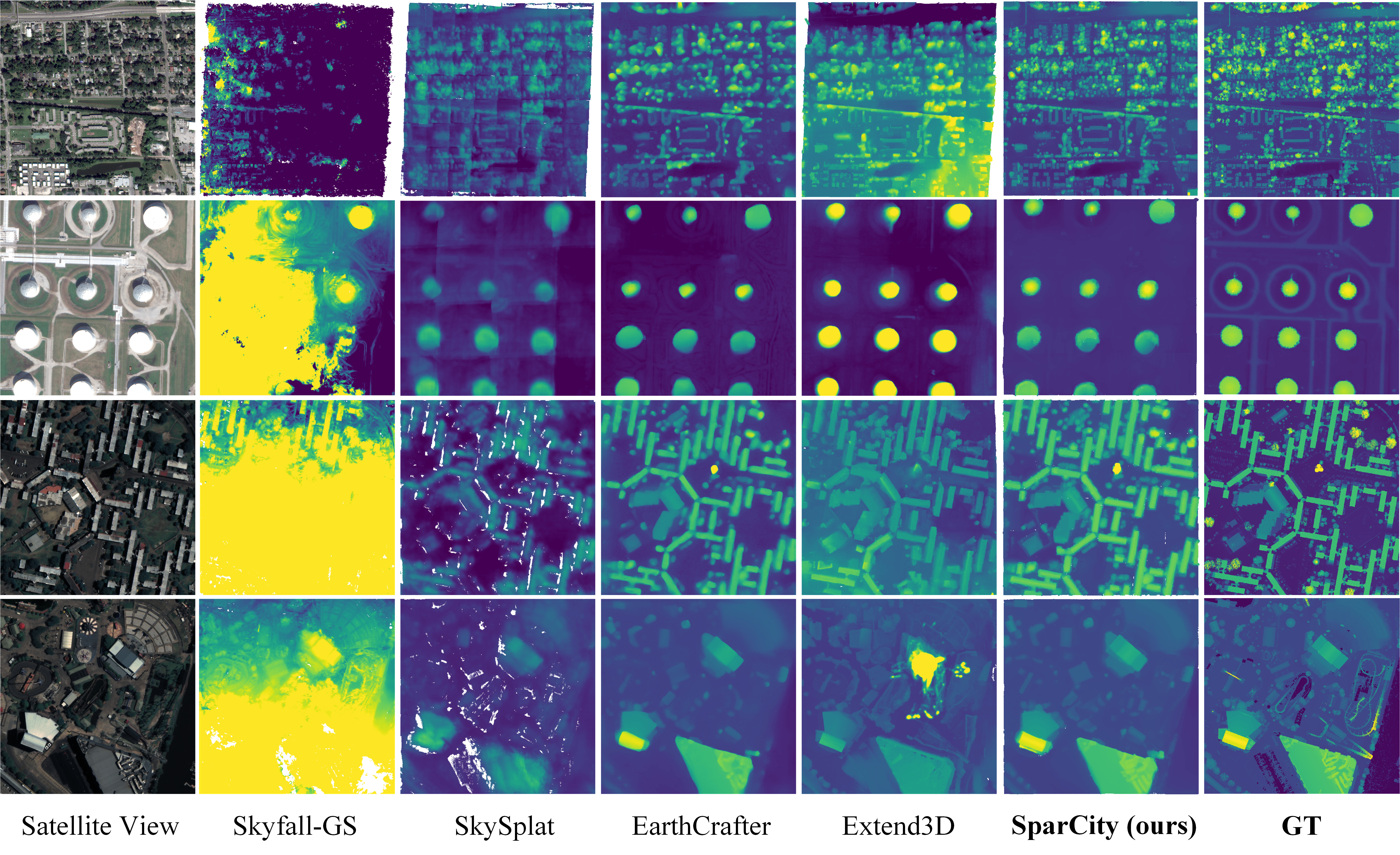}
  \caption{DSM comparison on JAX~022, OMA~212, IARPA~001, and IARPA~003.}
  \label{fig:dsm_comparison}
\end{figure}

\noindent{\fontencoding{OT1}\fontfamily{cmr}\fontseries{bx}\selectfont Evaluation metrics.} For 3D geometry, we rasterize the
expected depth of reconstructed Gaussians onto the reference grid, reporting
MAE and $\mathrm{PAG}_{2.5}$~\cite{Gao2023SatMVSF} against LiDAR
DSMs. For overhead visual fidelity, we evaluate novel-view synthesis over three
held-out satellite views using PSNR and LPIPS~\cite{Zhang2018LPIPS}. To evaluate
facade synthesis, we collect eight camera-matched Google Earth Studio
views per scene at 45$^\circ$ azimuth intervals and $\sim$40$^\circ$ elevation,
computing CLIP-FID~\cite{Kynkaanniemi2022ImageNetFID} and CMMD~\cite{Jayasumana2024CMMD} against these exported images to verify the structural and textural plausibility of facades.

\begin{table*}[!t]
  \centering
  \small
  \setlength{\tabcolsep}{4pt}
  \definecolor{scorebest}{HTML}{FFC2C5}
  \definecolor{scoresecond}{HTML}{FFE1C6}
  \renewcommand{\bestscore}[1]{\cellcolor{scorebest}\textbf{#1}}
  \renewcommand{\secondscore}[1]{\cellcolor{scoresecond}#1}
  \caption{Mean results across 11 regions. Geometry uses LiDAR Ground Truth DSMs; Satellite rendering is evaluated on held-out satellite views, while
  oblique rendering uses Google Earth Studio (GES) references.
  $\mathrm{PAG}_{2.5}$ counts predictions within 2.5\,m.
  CLIP-FID and CMMD use Google Earth oblique references.
  Best and second-best results have pale \colorbox{scorebest}{red} and
  \colorbox{scoresecond}{orange} backgrounds, respectively.}
  \label{tab:main_results}
  \begin{tabular*}{\textwidth}{@{\extracolsep{\fill}}lcccccc@{}}
    \toprule
    \multirow{2}{*}{\textbf{Method}} & \multicolumn{2}{c}{Geometry} & \multicolumn{2}{c}{Satellite rendering} & \multicolumn{2}{c}{Oblique rendering} \\
    \cmidrule(lr){2-3}\cmidrule(lr){4-5}\cmidrule(l){6-7}
    & MAE (m)$\downarrow$ & $\mathrm{PAG}_{2.5}$ (\%)$\uparrow$
    & PSNR (dB)$\uparrow$ & LPIPS$\downarrow$ & CLIP-FID$\downarrow$ & CMMD$\downarrow$ \\
    \midrule
    Skyfall-GS {\scriptsize(ECCV'26)} & 17.125 & 8.98 & 15.577 & 0.487 & 34.531 & 2.367 \\
    SkySplat {\scriptsize(AAAI'26)} & 3.213 & 56.14 & 12.181 & 0.462 & 52.961 & 2.820 \\
    EarthCrafter {\scriptsize(AAAI'26)} & \secondscore{2.835} & \secondscore{62.46} & \secondscore{17.188} & 0.453 & 38.528 & \secondscore{2.099} \\
    Extend3D {\scriptsize(CVPR'26)} & 4.851 & 40.55 & 17.080 & \secondscore{0.406} & \bestscore{22.644} & 2.100 \\
    \midrule
    SparCity (ours) & \bestscore{2.537} & \bestscore{67.54}
    & \bestscore{18.503} & \bestscore{0.313} & \secondscore{22.959} & \bestscore{1.226} \\
    \bottomrule
  \end{tabular*}
\end{table*}

\begin{figure*}[!t]
  \centering
  \includegraphics[width=\textwidth]{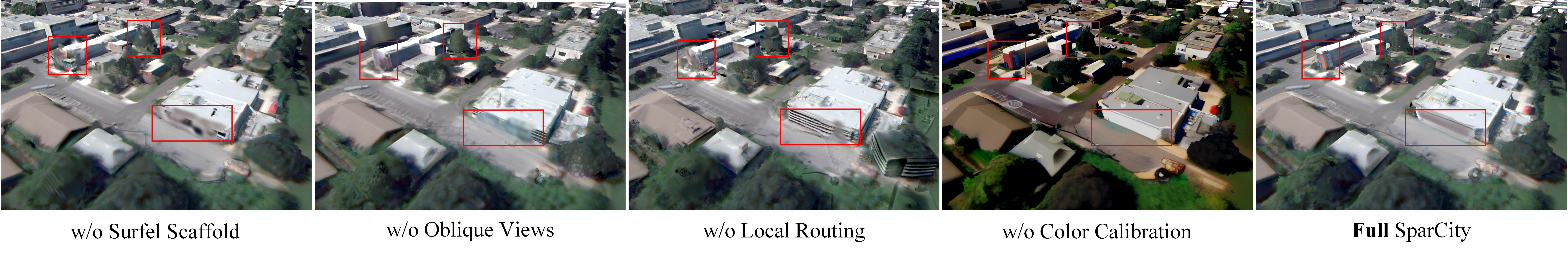}
  \caption{Component ablations under a shared oblique camera.}
  \label{fig:component_ablation}
\end{figure*}

\begin{table*}[!t]
  \centering
  \small
  \setlength{\tabcolsep}{4pt}
  \caption{Component ablation. Best results are shown in bold.}
  \label{tab:ablations}
  \begin{tabular*}{\textwidth}{@{\extracolsep{\fill}}lcccccc@{}}
\toprule
Variant & MAE (m)$\downarrow$ & $\mathrm{PAG}_{2.5}$ (\%)$\uparrow$ & PSNR (dB)$\uparrow$ & LPIPS$\downarrow$ & CLIP-FID$\downarrow$ & CMMD$\downarrow$ \\
\midrule
DSM only & 3.091 & 59.87 & \textbackslash & \textbackslash & \textbackslash & \textbackslash \\
w/o Surfel Scaffold & 2.946 & 61.05 & 18.394 & 0.334 & 23.625 & 1.714 \\
w/o Local Routing & 2.751 & 63.89 & 18.497 & 0.322 & 26.681 & 1.955 \\
w/o Oblique Views & 2.649 & 66.43 & 18.486 & 0.316 & 23.527 & 1.487 \\
w/o Color Calibration & \bestscore{2.537} & \bestscore{67.54} & 13.389 & 0.455 & 30.348 & 3.915 \\
\midrule
\bestscore{Full SparCity} & \bestscore{2.537} & \bestscore{67.54} & \bestscore{18.503} & \bestscore{0.313} & \bestscore{22.959} & \bestscore{1.226} \\
\bottomrule
\end{tabular*}

\end{table*}

\noindent{\fontencoding{OT1}\fontfamily{cmr}\fontseries{bx}\selectfont Experimental implementation.} We compare two reconstruction methods,
Skyfall-GS~\cite{Lee2025SkyfallGS} and SkySplat~\cite{Huang2026SkySplat}, with
two large-scale 3D scene generation methods, Extend3D~\cite{Yoon2026Extend3D}
and EarthCrafter~\cite{Liu2026EarthCrafter}. These competitors represent
scene-specific optimization, feed-forward satellite regression, and generative
scene synthesis under sparse satellite observations. To benchmark under
realistic sparse observations, both SparCity and Skyfall-GS strictly take two
RPC-calibrated satellite views as inputs, whereas SkySplat follows the
author's native three-view protocol. For SparCity, the algorithmic input DSM is
computed from these two satellite views using the open-source S2P
pipeline~\cite{DeFranchis2014Stereo} incorporating the foundation model
FoundationStereo~\cite{Wen2025FoundationStereo} as its dense matching module;
because EarthCrafter requires RGB-D inputs without a native satellite depth
estimator, we equip it with this identical stereo-derived DSM as its depth
channel for fair comparison. Extend3D's local poses are back-projected into
world geographic coordinates using the input RPCs before metric evaluation. All
experiments run on a single consumer-grade NVIDIA GeForce RTX 4090 GPU. Due to
memory constraints, SparCity, Extend3D, and EarthCrafter infer over
$280\times280$\,m geographic tiles and merge outputs in world coordinates,
whereas SkySplat operates on its native $256\times256$ image tiles~\cite{Huang2026SkySplat} and
Skyfall-GS optimizes full scenes. More details are provided in Supplementary Material B.
\par\endgroup

\subsection{Main results}
\label{sec:exp_main}
Table~\ref{tab:main_results} summarizes our quantitative performance across all
11 urban regions, with qualitative comparisons illustrated in
Figures~\ref{fig:qualitative_comparison} and~\ref{fig:dsm_comparison}.
SparCity outperforms existing paradigms on nearly all evaluation metrics, delivering
leading metric elevation accuracy, overhead visual fidelity, and ground-level facade realism.

In geometric accuracy evaluated against airborne LiDAR DSM ground truth,
SparCity demonstrates superior surface fidelity over satellite-specific and
generative baselines. This performance gap stems from fundamental differences
in geometric regularization under sparse orbital observations. Skyfall-GS is
hindered by poor structural initialization under sparse inputs, causing
subsequent iterative diffusion refinement to diverge and culminating in
catastrophic geometric collapse. While SkySplat recovers nadir depths
reasonably well, its supervision is strictly confined to overhead satellite
acquisitions; consequently, it fails to achieve stable multi-view consistency,
leaving hollow building structures and irregular surfaces. The training-free
Extend3D relies excessively on test-time optimization and easily overfits to
overhead satellite images and relative depth estimations, which distorts local
building geometry and blurs vertical facade details. Meanwhile, EarthCrafter
operates as a purely data-driven generative prior whose generalization
capability is inherently bounded by its training domain, leading to softened
structural boundaries and inaccurate facade extents.

In contrast, SparCity
tightly couples the generative prior with physical constraints by anchoring
the initial structure to the surfel scaffold and modifying the standard
cross-attention layers of the frozen TRELLIS backbone with local spatial
routing. 
\begin{figure}[!ht]
  \centering
  \includegraphics[width=\columnwidth]{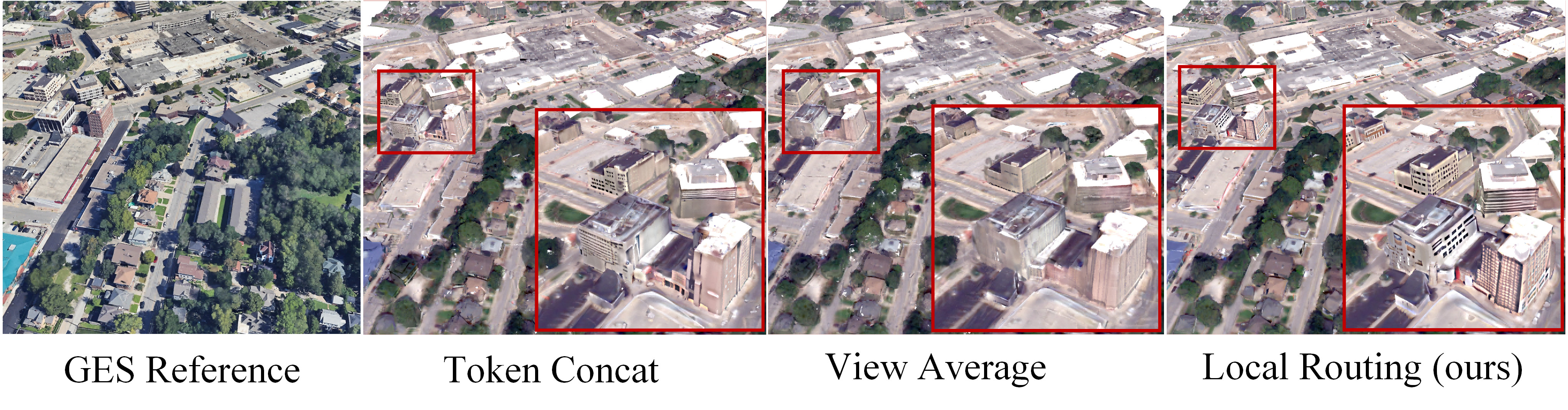}
  \caption{Multi-view condition comparison.}
  \label{fig:oma278_fusion}
\end{figure}
This design anchors absolute geometry while enabling watertight completion.
Regarding novel-view synthesis, SparCity delivers the highest overhead PSNR
and perceptual quality, while achieving the best CMMD for oblique facade
synthesis. The overhead fidelity benefits directly
from our color calibration, which resolves
domain-induced radiometric drift without suppressing fine surface details.
For ground-level walkthrough views, competing baselines either produce severe
structural tearing or suffer from excessive over-smoothing. SparCity
circumvents these artifacts through localized attention routing, which
selectively directs auxiliary oblique observations into vertical latent
queries while anchoring rooftops to verified orbital pixels. As shown in the
qualitative comparisons, this explicit correspondence yields clean
architectural contours and structurally sound facades. Fig.~\ref{fig:city_scale_result} shows an
approximately $5\,\text{km}^2$ city scene reconstructed from two
views by generating local tiles sequentially and merging calibrated Gaussians in world coordinates.
Per-scene results and additional comparisons are provided in Supplementary Material D.1 and D.2.

\subsection{Ablation studies}
\label{sec:exp_ablation}

\begingroup
\setlength{\parskip}{0pt}
We conduct comprehensive ablation studies to validate the necessity and
individual mechanisms of our key designs. Additional ablation results are provided in Supplementary Material C.

\noindent{\fontencoding{OT1}\fontfamily{cmr}\fontseries{bx}\selectfont Component ablation.}
Table~\ref{tab:ablations} and Figure~\ref{fig:component_ablation} evaluate the
constituent modules of our framework. Replacing our observation-anchored
surfel scaffold with raw DSM point coordinates leads to significant
degradation in elevation accuracy and surface hit rates. Without explicitly
defined free-space boundaries and unobserved vertical envelopes, the
generative model lacks structural bounding constraints, resulting in floating
artifacts and eroded building steps. Notably, Full SparCity consistently
outperforms the stereo DSM input itself. This improvement
demonstrates that the surfel scaffold provides a topologically sound initial
envelope, enabling the frozen TRELLIS foundation model to leverage its strong
generative prior for multi-view consistent structural completion. Furthermore, discarding
the spatial routing mechanism and directly applying view-wise averaging to multi-view conditions
reverts the framework to the view-wise average variant in Table~\ref{tab:oma278_fusion}, which
independently aggregates feature representations across views. This naive averaging smooths
away high-frequency geometric gradients and erodes sharp architectural edges, causing noticeable
geometric and perceptual degradation across novel views.  
\begin{table}[!ht]
  \centering
  \scriptsize
  \setlength{\tabcolsep}{2pt}
  \caption{Multi-view conditioning ablation.}
  \label{tab:oma278_fusion}
  \resizebox{\columnwidth}{!}{\begin{tabular}{@{}lrrrrrr@{}}
    \toprule
    Fusion & MAE (m)$\downarrow$ & $\mathrm{PAG}_{\textstyle 2.5}$ (\%)$\uparrow$
    & PSNR (dB)$\uparrow$ & LPIPS$\downarrow$ & CLIP-FID$\downarrow$ & CMMD$\downarrow$ \\
    \midrule
    Token Concat.& 2.683 & 66.19 & 18.500 & 0.317 & 24.784 & 1.429 \\
    View-wise Avg. & 2.751 & 63.89 & 18.497 & 0.322 & 26.681 & 1.955 \\
    Routed (ours) & \bestscore{2.537} & \bestscore{67.54} & \bestscore{18.503} & \bestscore{0.313} & \bestscore{22.959} & \bestscore{1.226} \\
    \bottomrule
  \end{tabular}}
\end{table}
Omitting auxiliary oblique
views preserves basic building silhouettes but deprives vertical queries of
crucial oblique assistance, yielding repetitive facade textures and unstable
geometric consistency. Finally, bypassing residual color calibration leaves
geometric metrics intact while causing an immediate collapse in overhead
rendering fidelity, proving that this lightweight adjustment effectively
rectifies generative color drift while remaining strictly decoupled from
structural synthesis.

\noindent{\fontencoding{OT1}\fontfamily{cmr}\fontseries{bx}\selectfont Multi-view conditioning ablation.}
Table~\ref{tab:oma278_fusion} and Figure~\ref{fig:oma278_fusion} further
examine multi-view feature integration strategies within the generative
stream. As analyzed above, standard token concatenation feeds all view tokens
indiscriminately into TRELLIS's native global cross-attention layers, inducing
cross-view feature bleeding that manifests as blurred boundaries and
inconsistent facade textures. View-wise averaging independently samples
latent representations and smooths away high-frequency geometric gradients,
eroding sharp architectural edges. In contrast, our satellite-anchored local
routing mechanism establishes explicit geometric projection bounds for both
satellite and oblique tokens, achieving the optimal balance between metric
geometric precision and photorealistic visual consistency.
\par\endgroup

\section{Conclusion}
\label{sec:conclusion}
We have introduced SparCity for reconstructing city-scale 3D Gaussian scenes from
sparse satellite stereo pairs. By pairing a surfel scaffold with projection-routed attention
inside a frozen 3D foundation model, the approach grounds observed overhead surfaces in physical coordinates
while synthesizing plausible vertical facades. Evaluations on US3D and IARPA benchmarks confirm clear gains
in metric elevation and oblique visual quality over both optimization and unconstrained generative
baselines. Since the pipeline still relies on an algorithmic DSM, deriving geometric representations with
absolute elevation directly from raw imagery and generative models remains a key direction to eliminate
multi-stage dependencies.

\clearpage
{\small
\bibliographystyle{ieeenat_fullname}
\bibliography{main}
}

\end{document}